\documentclass[fleqn,10pt]{wlscirep}
\usepackage[utf8]{inputenc}
\usepackage[T1]{fontenc}
\usepackage{makecell}
\usepackage{subcaption}
\usepackage{soul}
\usepackage{comment,multirow}
\usepackage{hyperref}
\usepackage{subcaption}
\usepackage{float}
\usepackage{booktabs}
\usepackage{tabularx}
\usepackage{array}
\usepackage{enumitem}

\title{W3-PPG: A synchronized multimodal dataset of PPG and inertial signals from multiple wearable devices}

\author[1,$\dag$]{Sofía Escobar Londoño}
\author[1,$\dag$]{Danna Valentina Barrientos Garcia}
\author[1,2]{Irene Rechichi}
\author[1,3]{Gianluca Amprimo}
\author[1]{Gabriella Olmo}
\author[1,2,*]{Luigi Borzì}

\affil[1]{Department of Control and Computer Engineering, Politecnico di Torino, Turin, Italy}
\affil[2]{Polito BIOMed Lab -- Biomedical Engineering Laboratory, Politecnico di Torino, Turin, Italy}
\affil[3]{Institute of Electronics, Computer and Telecommunication Engineering, National Research Council, Turin, Italy}

\affil[$\dag$]{these authors contributed equally to this work.}
\affil[*]{corresponding author: luigi.borzi@polito.it}

\begin{abstract}
We present W3-PPG, a multimodal wearable-sensor dataset collected from 48 healthy subjects to support the development and evaluation of methods for physiological signal processing, activity recognition, and wearable sensing. The dataset comprises synchronized recordings from three wearable (prototype, consumer, research-grade) devices  equipped with photoplethysmography (PPG) and inertial sensors, with two devices placed on the forearm and one on the earlobe. In addition to the sensor recordings, comprehensive demographic and biometric information was collected, including age, sex, skin phototype, height, weight, arm length, forearm circumference, and other anthropometric characteristics. All recordings from the different devices were temporally synchronized, enabling the joint analysis of physiological and inertial signals across body locations. Participants performed a series of standardized activities representative of common daily-life movements, including sitting, standing, walking, drinking, writing on a laptop, using a telephone, and postural transitions, which were temporally annotated to provide precise activity-level information. The resulting dataset provides a multimodal resource for investigating motion-related artefacts in PPG signals and developing artefact-removal methods, evaluating PPG-based heart-rate estimation under different movement conditions, and assessing the influence of skin phototype and anthropometric characteristics on sensing performance. Furthermore, the simultaneous acquisition from multiple wearable devices and body locations enables comparative analysis of signal quality and device performance. 
\end{abstract}

\begin{document}

\flushbottom
\maketitle

\thispagestyle{empty}

\section*{Background \& Summary}

Photoplethysmography (PPG) is widely used in wearable devices for non-invasive monitoring of cardiovascular and physiological parameters, including heart rate, heart-rate variability, and blood oxygen saturation. Its low cost, compact form factor, and suitability for continuous monitoring have enabled its integration into smartwatches, fitness trackers, and medical wearables. However, PPG measurements are highly sensitive to motion. Relative movement between the sensor and skin can alter contact conditions, tissue deformation, and optical coupling, introducing artefacts that may overlap with the cardiac signal and substantially degrade physiological measurements \cite{allen2007photoplethysmography,maeda2011difference}.

The use of inertial measurements alongside PPG has therefore become a common strategy for characterizing and mitigating motion artefacts. Existing approaches include adaptive filtering, spectral methods, signal-quality assessment, and machine- and deep-learning techniques \cite{zhang2015troika,zhang2015joint,reiss2019deep}. Their performance, however, depends strongly on the characteristics of the data used for development and evaluation, including the type and intensity of movement, sensing location, hardware configuration, synchronization, and availability of physiological reference signals.

Several public datasets (Table \ref{tab:ppg_datasets}) have supported progress in this area. TROIKA and the BAMI datasets primarily investigate controlled physical activities such as walking and running, with synchronized PPG, inertial measurements, and ECG reference signals \cite{zhang2015troika,lee2019motion,chung2020deep}. The Wrist PPG During Exercise database similarly provides PPG, accelerometer, gyroscope, and ECG recordings during walking, running, and cycling \cite{jarchi2017description}. PPG-DaLiA extended this setting to a broader range of daily-life activities, including walking, cycling, driving, desk work, and transitions, and was specifically designed to provide a naturalistic benchmark for motion-robust heart-rate estimation \cite{reiss2019deep}. Other datasets, such as the Pulse Transit Time PPG Dataset and EarSet, provide additional multimodal sensing configurations and specialized movement protocols \cite{mehrgardt2022ptt,montanari2023earset}. Together, these resources have enabled reproducible evaluation of motion-robust PPG algorithms.

\begin{table}[H]
    \centering
    \resizebox{0.995\textwidth}{!}{
    \begin{tabular}{p{3.2cm}| p{1.2cm} p{5.5cm} p{4.5cm} p{4.5cm} p{5.0cm}}
    \toprule
    \textbf{Dataset (year)} &
    \textbf{Subjects} &
    \textbf{Sensor setup} &
    \textbf{Tasks/activities} &
    \textbf{Annotations / marked events} &
    \textbf{Demographic and anthropometric information} \\
    \midrule

    IEEE SP Cup / TROIKA
    \cite{zhang2015troika}
    (2015)
    &
    12
    &
    PPG (2 green channels) + ACC on the wrist, chest ECG. 
    &
    Walking, jogging and running on a treadmill; intensive physical exercise.
    &
    ECG-derived HR ground truth and ECG R-peaks; recording identifier.
    &
    Sex (12 males), age (18--58 years), limited anthropometric information.
    \\
    \midrule

    Wrist PPG During Exercise
    \cite{jarchi2017description}
    (2017)
    &
    8
    &
    Shimmer3 GSR+: PPG (green LED) on earlobe, ACC and GYRO on wrist; chest ECG.
    &
    Walking, running and cycling on treadmill/exercise bike.
    &
    Manually identified ECG R-peaks; ECG-derived HR as reference. Activity type is encoded by record labels.
    &
    Sex (3 M, 5 F), age (22--32 years), limited anthropometric information.
    \\
    \midrule

    PPG-ACC
    \cite{biagetti2020dataset}
    (2020)
    &
    7
    &
    Wrist-worn PPG (green LED) and ACC.
    &
    Resting, squatting and stepping exercises.
    &
    Activity labels are provided through separate recordings/files.
    &
    Sex (3 M, 4 F), age (20--52 years), height, weight, BMI.
    \\
    \midrule

    BAMI-I
    \cite{lee2019motion}
    (2019)
    &
    24
    &
    Custom wrist-worn device with PPG (3 green LEDs) + ACC and GYRO; chest ECG. 
    &
    Resting, walking and running on a treadmill, including different running/walking speeds.
    &
    ECG-derived HR reference; activity/protocol segments corresponding to rest, walking and running.
    &
    Sex (10 M, 14 F), age ($26.9 \pm 4.8$ years), limited anthropometric information.
    \\
    \midrule

    PPG-DaLiA
    \cite{reiss2019deep}
    (2019)
    &
    15
    &
    Empatica E4 wrist device: PPG + ACC; RespiBAN chest device: ECG, ACC, respiration.
    &
    Sitting, stair climbing, table soccer, cycling, driving, lunch, walking and desk work, plus transition periods.
    &
    Activity labels; ECG R-peaks and 8-s window HR ground truth.
    &
    Sex (7 M, 8 F), age (20--40 years), height, weight, skin type, sports activity.
    \\
    \midrule

    Pulse Transit Time PPG
    \cite{mehrgardt2022ptt}
    (2022)
    &
    22
    &
    Multiple PPG sites and wavelengths (green, red, infrared); ACC and GYRO; 3-lead ECG.
    &
    Sitting, walking and running.
    &
    ECG R-peaks are automatically detected and manually verified; activity encoded in record names.
    &
    Sex (16 M, 6 F), Age (20--53), Weight. 
    \\
    \midrule

    EarSet
    \cite{montanari2023earset}
    (2023)
    &
    30
    &
    Custom in-ear PPG (3 LEDs) + ACC and GYRO on both ears; chest ECG and respiration.
    &
    16 head, facial and full-body motions, including nodding, head shaking, head tilting, eye movements, facial expressions, speaking, chewing, walking and running.
    &
    Motion/activity-specific recordings; PPG configuration changes are timestamped.
    &
    Sex (18 M, 12 F), age (20--49 years), Fitzpatrick skin type.
    \\
    \midrule
    \midrule

    \textbf{W3-PPG}
    (2026)
    &
    48
    &
    Custom prototype: PPG (red, green, infrared LEDs) + ACC and GYRO on forearm; Shimmer3 GSR+: PPG + ACC and GYRO on ear lobe; Polar Verity Sense: PPG + ACC on forearm.
    &
    Sitting, standing, walking, drinking, laptop writing, telephone use, sit-to-stand and stand-to-sit transitions.
    &
    Precisely temporally annotated activity intervals; synchronized PPG and inertial recordings across all devices and body locations; video-based temporal reference.
    &
    Sex (21 M, 27 F), age (23--71 years), skin phototype, height, weight, arm length, forearm circumference and additional anthropometric characteristics.
    \\

    \bottomrule
    \end{tabular}}
    \caption{Overview of publicly available datasets containing PPG and inertial measurements relevant to wearable heart-rate estimation, activity recognition, and motion-artifact analysis. PPG: photoplethysmography; ACC: accelerometer; ECG: electrocardiography; HR: heart rate; IMU: inertial measurement unit.}
    \label{tab:ppg_datasets}
\end{table}

From a broader wearable-sensing perspective, several aspects remain insufficiently represented jointly in existing PPG datasets. As summarized in Table \ref{tab:ppg_datasets}, existing datasets include 7–-30 participants, whereas W3-PPG includes 48 participants aged 23–71 years. This age range extends beyond those reported for the other datasets, including TROIKA (18–58 years), PPG-ACC (20–52 years), and EarSet (20–49 years), while several others primarily cover young participants \cite{jarchi2017description,reiss2019deep}. Existing datasets also vary in sensing configuration and measurement location: most use wrist-worn sensors, whereas EarSet focuses on in-ear sensing and Pulse Transit Time PPG incorporates multiple PPG measurement sites \cite{montanari2023earset,mehrgardt2022ptt}. The availability of gyroscopic measurements, multiple PPG wavelengths, and synchronized recordings across devices and anatomical locations also varies. Moreover, several datasets emphasize structured exercise protocols, such as treadmill walking and running \cite{zhang2015troika,jarchi2017description,lee2019motion,chung2020deep}, while everyday activities involving localized upper-limb movements and postural transitions are less directly represented. Participant characterization is similarly heterogeneous, particularly regarding skin phototype and detailed anthropometric measurements, despite evidence that skin pigmentation and other subject- and measurement-related factors can influence optical sensing performance \cite{singh2024skin}. Finally, fine-grained temporal annotations supported by video observations and synchronized recordings across wearable systems can facilitate the investigation of motion-induced signal changes, but these capabilities are not consistently represented together in existing resources.

To address these gaps, we introduce W3-PPG, a multimodal wearable-sensor dataset acquired from 48 healthy subjects using three distinct PPG-based systems: a custom prototype, a Shimmer3 GSR+ research device, and the consumer-grade Polar Verity Sense. All devices are positioned on the forearm, while the Shimmer3 PPG sensor is placed on the earlobe. The custom prototype incorporates red, green, and infrared LEDs, and the systems provide complementary inertial measurements, including accelerometer and gyroscope signals where available. This configuration supports comparisons across sensing platforms and anatomical locations, complementing existing resources based predominantly on a single wearable platform or measurement site.
W3-PPG covers everyday activities and postural transitions, including sitting, standing, walking, drinking, laptop writing, telephone use, and sit-to-stand and stand-to-sit transitions. These tasks encompass locomotion, localized upper-limb movements, and changes in posture, extending the range of movement conditions represented by exercise-focused datasets and complementing specialized motion protocols such as those in EarSet \cite{montanari2023earset}. Activity intervals are annotated at a fine temporal resolution using video-based temporal references, supporting activity-specific analyses of PPG degradation and the reproducible evaluation of signal-processing methods.
The dataset also provides detailed participant characterization, including age, sex, skin phototype, height, weight, arm length, forearm circumference, and additional anthropometric measurements. While some existing datasets report selected demographic or physiological variables, such as height, weight, and skin type in PPG-DaLiA or skin tone in EarSet \cite{reiss2019deep,montanari2023earset}, W3-PPG combines skin phototype with detailed upper-limb anthropometry. These data enable investigations of subject-dependent variability and potential associations between participant characteristics and optical signal quality, including the performance of wearable PPG across different skin pigmentation groups \cite{singh2024skin}.
The main contributions of W3-PPG are:

\noindent (i) a dataset comprising 48 participants across a broad adult age range, with three synchronized wearable systems capturing PPG and complementary inertial signals at the forearm and earlobe;

\noindent (ii) a diverse sensing configuration incorporating red, green, and infrared PPG wavelengths in the custom prototype, supporting cross-device and cross-location analyses;

\noindent (iii) fine-grained temporal annotations of everyday activities and postural transitions, supported by video-based temporal references; and

\noindent (iv) detailed demographic and anthropometric characterization, including skin phototype and upper-limb measurements, supporting investigations of subject-dependent variability in wearable optical sensing.

The remainder of the paper is organized as follows. Section \hyperref[sec:methods]{Methods} describes participant enrollment, subjects' characteristics, sensor configuration, data acquisition, and processing. Section \hyperref[sec:data_records]{Data Records} describes the dataset organization and characteristics. Section \hyperref[sec:technical_validation]{Technical Validation} presents the technical validation of the dataset.

\section*{Methods}\label{sec:methods} 

\subsection*{Participants}

Data collection was conducted between May and October 2026 at the Politecnico di Torino facilities. Subjects were recruited if they had no known cardiovascular, neurological, or
musculoskeletal conditions, and without motor impairments that could affect the quality of the data collected.
A total number of 48 healthy subjects (21 M, 27 F) were enrolled, with a mean age of 41.7 years (range: 23--71 years) and different skin phototypes.
Detailed demographic and anthropometric information is provided in Table~\ref{tab:subjects}. 
All participants provided their written informed consent prior to enrollment and were free to quit the experiments at any time. The study was approved by the Ethics Committee for Research of Politecnico di Torino (CER-Polito, approval number 3441/2026), Turin, Italy, and was conducted according to the Declaration of Helsinki.

\begin{table}[H]
    \centering
    \resizebox{0.99\textwidth}{!}{
    \begin{tabular}{p{1.7cm} p{1cm} p{1.5cm} p{2cm} p{3cm} p{3cm} p{3cm}}
    \toprule
    \textbf{Age (years)} & \textbf{Sex} & \textbf{BMI ($Kg/{m^2}$)} & \textbf{Arm length (cm)} & \textbf{Arm circumference (cm)} & \textbf{Skin phenotype} & \textbf{Physical activity level} \\
    \midrule
    41.7 $\pm$ 14.3 & 21 M, 27 F & 23.8 $\pm$ 3.6  &  53.2 $\pm$ 3.6 & 25.5 $\pm$ 2.4 & Type I: 8,
Type II: 13,
Type III: 18,
Type IV: 8,
Type VI: 1 & Sedentary: 5, Light active: 22, 
Moderately active: 15, Very active: 6\\
    \bottomrule
    \end{tabular}} \caption{Demographic and anthropometric information. BMI: body mass index. \label{tab:subjects}}
\end{table}

Arm length was calculated as the linear distance between shoulder and wrist with the arm completely extended.
Arm circumference was calculated as the circumference of the forearm, measured just below the elbow.
Skin phenotype was classified according to the Fitzpatrick scale, as described in the following. Type I: very fair skin (always burns, never tans);
Type II: fair skin (usually burns, tans minimally);
Type III: medium skin (sometimes burns, tans uniformly);
Type IV: olive skin (rarely burns, tans easily);
Type V: brown skin (very rarely burns, tans very easily).
Type VI: dark brown or black skin (never burns, tans very easily).
Physical activity level was classified into the following four main categories. 
Sedentary: minimal movement beyond daily tasks like washing dishes or light household chores; 
Lightly active: engages in about three hours of exercise per week in addition to daily tasks, such as walking, yoga, or dancing; 
Moderately active: participates in moderate-intensity activities most days, such as brisk walking, doubles tennis, or raking the yard; 
Very active: performs vigorous-intensity activities regularly, like running, jogging, or strenuous fitness classes.

\subsection*{Wearable devices}

Three wearable devices were used for data acquisition: a custom-built prototype, a Shimmer3 GSR+ unit, and a Polar Verity Sense. All three systems provided PPG and inertial measurements, although they differed in sensing configuration, number of optical channels, and acquisition hardware. An additional Nordic Thingy:52 was used exclusively as a synchronization reference.
The main characteristics of the sensing systems are summarized in Table~\ref{tab:sensor_characteristics}.

\begin{table}[htbp]
\centering
\footnotesize
\setlength{\tabcolsep}{4pt}
\renewcommand{\arraystretch}{1.2}

\begin{tabularx}{\textwidth}{
    >{\raggedright\arraybackslash}p{2.7cm}
    *{4}{>{\raggedright\arraybackslash}X}
}
\toprule
\textbf{Specification} &
\textbf{Shimmer} &
\textbf{Polar} &
\textbf{Persimmon} &
\textbf{Nordic} \\
\midrule

\multicolumn{5}{l}{\textit{General specifications}} \\
\addlinespace[2pt]

Device model
& Shimmer3 GSR+
& Verity Sense
& STM MOR4.3
& Thingy:52 (NRF6936) \\

Dimensions (cm)
& $6.5 \times 3.2 \times 1.2$
& $3 \times 3 \times 1$
& $9 \times 1.5 \times 0.5$
& $6 \times 6 \times 1.5$ \\

Weight (g)
& 30
& 5
& 17
& 47 \\

\midrule
\multicolumn{5}{l}{\textit{Sensing capabilities}} \\
\addlinespace[2pt]

Motion sensors
& 3-axis accelerometer; 3-axis gyroscope
& 3-axis accelerometer
& 3-axis accelerometer; 3-axis gyroscope
& 3-axis accelerometer; 3-axis gyroscope; compass \\

Other sensors (not used)
& Electrodermal activity (EDA), Magnetometer
& --
& EDA; temperature; ECG
& Microphone; speaker; humidity; temperature; pressure; gas; colour; light \\

Sampling rate (Hz)
& 128
& 55
& 128
& 64 \\

Sensor range
& Accelerometer: [$\pm 2$, $\pm 16\,g$];
  gyroscope: [$\pm 250$, $\pm 4000\,^\circ/\mathrm{s}$]
& Accelerometer: [$\pm 2$, $\pm 16\,g$]
& Accelerometer: [$\pm 2$, $\pm 16\,g$];
  gyroscope: [$\pm 250$, $\pm 4000\,^\circ/\mathrm{s}$]
& Accelerometer: [$\pm 2$, $\pm 16\,g$];
  gyroscope: [$\pm 250$, $\pm 2000\,^\circ/\mathrm{s}$] \\

\midrule
\multicolumn{5}{l}{\textit{Data acquisition}} \\
\addlinespace[2pt]

Data transmission
& Bluetooth Low Energy (BLE)
& BLE
& BLE
& BLE \\

Data collection device/software
& Laptop; Consensys Pro
& Smartphone; Polar Sensor Logger
& Laptop; Bio2Bit Windows App
& Smartphone; IoT4C-BAN App \\

Video recording
& No
& No
& No
& 30 fps; synchronized with IMU data for annotation \\

\bottomrule
\end{tabularx}

\caption{Technical specifications and data acquisition characteristics
of the wearable devices used in this study.}
\label{tab:sensor_characteristics}
\end{table}

The custom prototype (MOR4.3, ST Microelectronics, Italy), referred to as Persimmon hereafter, was developed to provide simultaneous multi-wavelength PPG and inertial measurements. It integrates a PPG module with three optical excitation channels based on red, green, and infrared light-emitting diodes, together with a 3-axis accelerometer and a 3-axis gyroscope. The availability of multiple optical wavelengths enables the analysis of PPG signals acquired under different optical conditions, while the co-located inertial sensors provide information about linear and rotational motion affecting the optical measurement. The device can also record ECG, bioimpedance, temperature, and galvanic skin response; however, only PPG and inertial signals were collected and analysed in this study.

The Shimmer3 GSR+ (Shimmer Research, Ireland), referred to as Shimmer hereafter, is a modular wearable sensing platform equipped with a PPG sensor and inertial measurement capabilities, including a 3-axis accelerometer and a 3-axis gyroscope. The device was used to acquire both optical and inertial signals simultaneously. Its PPG sensing element was connected to the Shimmer unit through the available sensor interface, allowing the optical measurement site to be separated from the location of the inertial unit. This configuration was exploited in the present study to obtain a PPG reference signal from a different anatomical site, as described in the following section.

The Polar Verity Sense (Polar, Finland), referred to as Polar hereafter, is a commercially available optical heart-rate sensor providing PPG and 3-axis accelerometry. The device integrates the optical sensing and inertial measurement components into a compact wearable form factor and records the signals through its proprietary acquisition system. The Verity Sense was included to provide a commercially available reference platform and to enable comparison between the custom prototype and a widely used consumer-grade wearable sensor.

An additional Nordic Thingy:52 (Nordic Semiconductor, Norway), referred to as Nordic hereafter, was used solely for synchronization purposes. The device provides inertial measurements through an integrated 3-axis accelerometer and 3-axis gyroscope. In addition to motion sensors, the device includes a microphone and speaker, and humidity, temperature, pressure, gas, color and light sensors. However, only the triaxial accelerometer was recorded and used in this study. It was not used for physiological signal acquisition or subsequent signal-processing analyses. Instead, its inertial recordings were used to identify the synchronization movements performed at the beginning and end of each recording and to establish the temporal correspondence between the wearable recordings and the video-based annotations. The synchronization process between Nordic data and video, and Nordic data and signals from the other devices is described in detail in the following sections.

\subsection*{Sensor setup and communication}

The three wearable devices were positioned to enable simultaneous acquisition of PPG and inertial signals from the forearm while providing an additional PPG measurement from a comparatively motion-robust anatomical site. The Persimmon and Polar were placed on the participant's forearm, with the two devices positioned on the same arm to enable direct comparison of their PPG and inertial recordings under comparable movement conditions. The Shimmer inertial unit was positioned on the wrist of the same arm, while its PPG sensing element was placed on the earlobe. This configuration allowed the Shimmer system to simultaneously provide wrist inertial measurements and an earlobe PPG signal.

The earlobe was selected as the PPG measurement site because it is less affected by the arm movements performed during the experimental protocol than the forearm. Consequently, the earlobe PPG signal provides a comparatively stable physiological reference against which the effects of motion on the forearm-mounted PPG signals can be investigated. The relative positioning of the devices was kept consistent across participants, while the attachment was adjusted as necessary to ensure stable skin contact and comfortable use throughout the protocol.

The Nordic device was attached to the same experimental setup and used exclusively to provide an inertial reference for synchronization with the video recording. At the beginning and end of each recording, participants performed standardized arm-shaking movements that were simultaneously captured by all four inertial sensing systems. These events served as temporal landmarks for the subsequent alignment of the independent recordings with the video timeline.

\begin{figure}[h]
    \centering
     \includegraphics[width=0.7\linewidth]{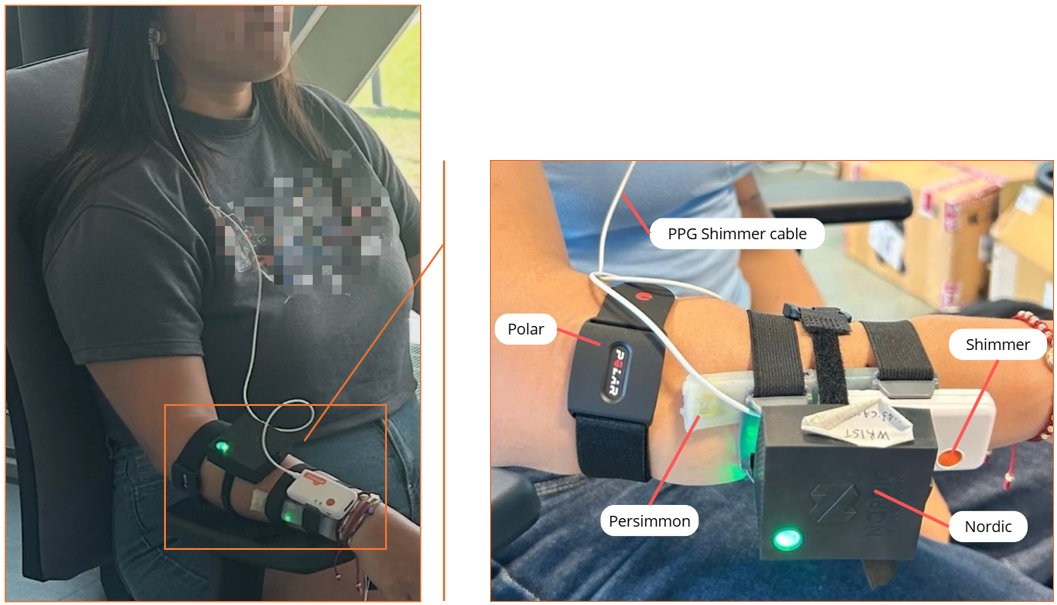}
        \caption{Sensor placement.}
        \label{fig:sensor_placement}
\end{figure}

The specific sensor placement is illustrated in Figure \ref{fig:sensor_placement}.

The sensing systems operated as independent acquisition platforms. The Persimmon streamed its PPG and inertial signals to a laptop Acer Nitro 5 running the Bio2Bit WinApp (ST Microelectronics, Italy), which provided real-time visualization of the acquired channels. The Shimmer unit was configured and monitored using the Consensys software running on a separate HP Elitebook 820 G3 laptop. Data from the Polar Verity Sense were acquired using the Polar Sensor Logger mobile application \cite{polar_sensor_logger}, running on a Xiaomi Redmi Note 15 Pro smartphone. All the devices transmitted data via Bluetooth low energy (BLE).

The Nordic Thingy:52 communicated via BLE with an Android smartphone (Realme 7 Pro) running the  IoT4C--BAN mobile application described in Demrozi et al.~\cite{demrozi2023low}. The smartphone was mounted on the tripod used to record the experimental video and simultaneously received the Nordic inertial data and recorded video at 30 frames per second (fps). The Nordic and video recordings therefore provided the temporal reference required to associate the independently acquired wearable signals with the frame-based annotations. This system has been used in previous data collections with multiple inertial modules on different body parts \cite{Borzi2025jpd,fog_star}.

\subsection*{Experimental protocol}

\begin{figure}[h]
    \centering
     \includegraphics[width=0.9\linewidth]{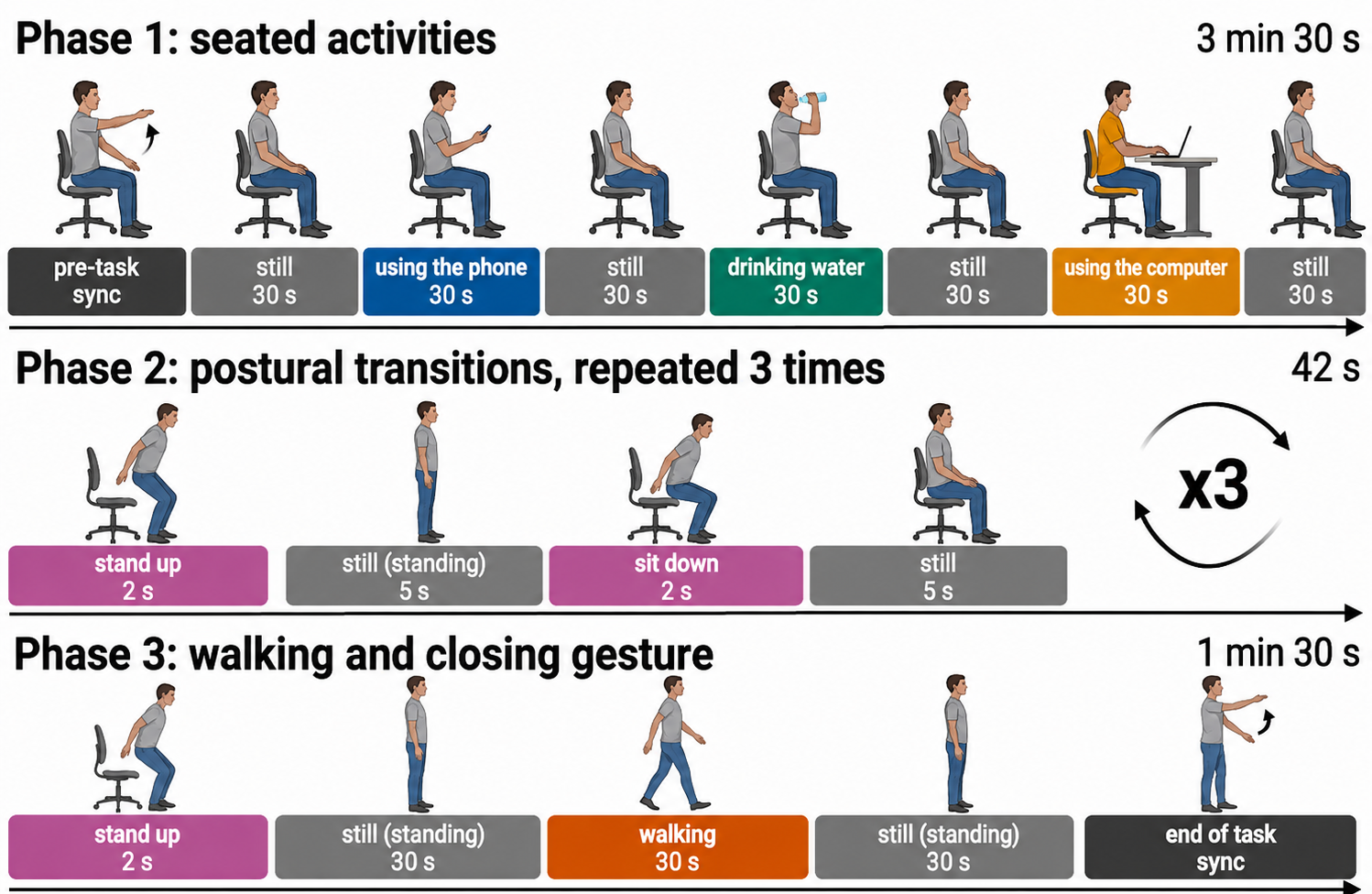}
        \caption{Schematic representation of the sequence of tasks and their timing.}
        \label{fig:protocol}
\end{figure}

Participants performed a set of standardized motor tasks designed to represent common daily-life activities, gait, and postural transitions. Clear instructions were provided before each task, and participants were free to withdraw from the study at any time. The experimental protocol comprised eight activities organized into three consecutive phases. The protocol is illustrated in Figure~\ref{fig:protocol}, and the individual phases are described below.

In the first phase, participants were seated comfortably on a chair and alternated between a relaxed seated posture and a series of upper-limb motor tasks. Each condition lasted 30~s, with a 30~s rest interval between consecutive motor tasks. The activities included using a mobile phone for chatting and making a phone call, opening a bottle of water, drinking from the bottle and closing it, and typing on a laptop keyboard. The relaxed seated periods provided a static reference condition between the motor tasks.
In the second phase, participants performed repeated sit-to-stand and stand-to-sit transitions. Starting from a seated position, participants were instructed to stand up, remain standing for 5~s, and then sit down. The sequence was repeated three times to capture the transient changes associated with repeated postural transitions.
In the third and final phase, participants stood up and remained stationary for 30~s, followed by 30~s of walking and a further 30~s of stationary standing. This phase was designed to capture the changes in PPG and inertial signals associated with sustained locomotion and the transition between static and dynamic conditions.
All activities were performed according to standardized instructions. The start and end of each activity were subsequently identified from the video recordings, enabling the generation of frame-based temporal annotations and the assignment of activity labels to the recorded sensor signals.

To establish temporal correspondence among the independently acquired recordings, a standardized arm-shaking sequence was performed at both the beginning and the end of each recording session. These movements were simultaneously captured by the inertial sensors of the wearable devices positioned on the forearm and by the Nordic device used as the synchronization reference.
The landmarks were used to determine the temporal correspondence between each primary wearable recording and the Nordic reference. Because the Nordic and the video were acquired simultaneously using the smartphone, the aligned wearable recordings could subsequently be mapped to the corresponding video frames. This procedure placed the PPG and inertial recordings from the different wearable systems on a common temporal axis and enabled their association with the frame-based activity annotations.

\subsection*{Data processing} 

\textbf{Data standardization: } The original data were provided in different file formats: binary (Persimmon), TXT (Nordic and Polar), and CSV (Shimmer). Inertial data were initially expressed in different units depending on the device: m/s² for Shimmer, mg for Polar, an internal scale for Persimmon, and g for Nordic. All inertial signals were converted to a common unit of $g$. The PPG signals were retained in their original dimensionless scale. The original sampling frequencies were 128 Hz for Shimmer, 55 Hz for Polar, 128 Hz for Persimmon, and 64 Hz for Nordic. To enable consistent signal processing and comparison across devices, all signals were resampled to a common sampling frequency of 128 Hz using spline interpolation.
At the end of the standardization stage, each recording from the different devices was represented as a standardized CSV file containing the signals of interest together with their corresponding device-specific timestamps. At this stage, the four devices retained independent time bases, and no temporal alignment between recordings was assumed. Temporal correspondence across devices is described in the following sections.

\begin{figure}[h]
    \centering
    \includegraphics[width=0.99\linewidth]{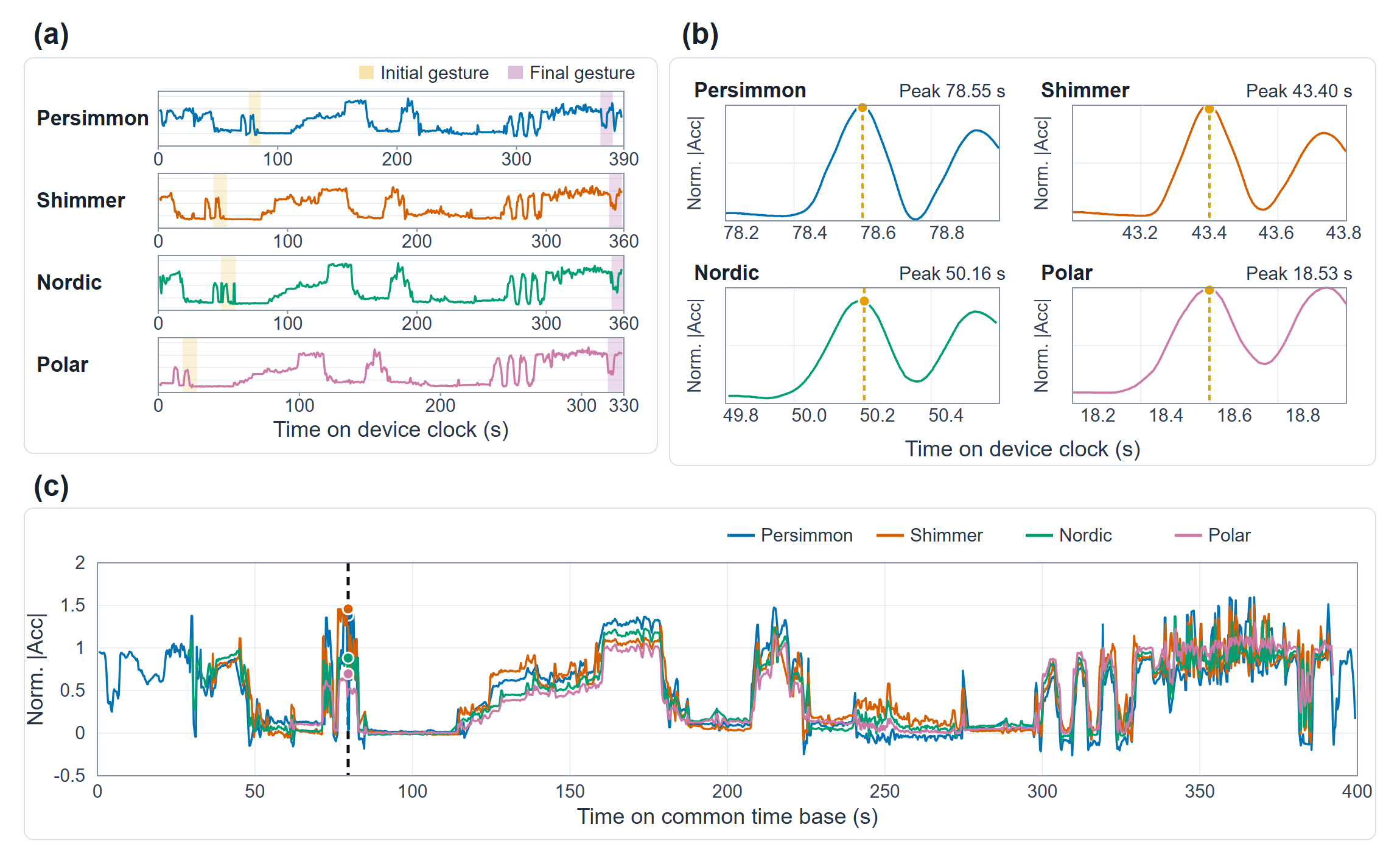}
\caption{Sensor synchronization process for one representative recording. (a) Normalized acceleration magnitude of each device on its own clock; the initial (yellow) and final (purple) arm-shaking gestures are shaded. (b) Close-up of the initial gesture, with the peak selected as synchronization instant in each device. (c) Signals after temporal alignment on a common time base, with all synchronization peaks coinciding (dashed line).}
\label{fig:sensor_synchronization}
\end{figure}

\textbf{Sensor synchronization: }
The synchronization process is visually described in Figure~\ref{fig:sensor_synchronization}, where raw signals are presented in panel (a), the synchronization peaks in panel (b), and the resulting aligned signals in panel (c).
Because the four devices operated on independent clocks and were started manually at different times, temporal synchronization was required before joint analysis. The arm-shaking movements performed at the beginning of the protocol were used as synchronization landmarks, as they generated a distinct acceleration transient simultaneously across all devices attached to the same arm. For each sensor, the acceleration magnitude was calculated and normalized to a common scale, allowing the four signals to be visualized and compared simultaneously. The peaks corresponding to the arm-shaking movement were then identified, with Persimmon used as the reference time base. The temporal offset of each remaining device was estimated from the difference between its selected peak and the corresponding peak in Persimmon, and this offset was applied to its complete timeline. Finally, the recordings were trimmed to the common time interval in which all required signals were available.

\textbf{Video annotation.}
Following device synchronization, the video recording was aligned with the common sensor time base using the Nordic acceleration stream. Since the Nordic data and video were acquired using the same smartphone application, they shared a common acquisition clock. The synchronization event previously identified in the Nordic acceleration signal therefore provided the temporal reference for linking the video to the synchronized sensor recordings.
A custom graphical user interface (GUI) was developed in MATLAB (version 2025a) to facilitate video annotation. An operator reviewed each recording frame by frame and marked the beginning and end of each activity or task using two key presses. The selected video frames were associated with the corresponding activity labels, allowing each frame within an annotated interval to be assigned a specific activity. The annotations were performed sequentially until the complete protocol was covered, while frames outside the annotated intervals remained unlabelled.
The resulting frame-level activity labels were subsequently transferred to the sensor signals by mapping the video-frame timestamps onto the common sensor time base, taking into account the video frame rate (30 fps) and the 128 Hz sampling frequency of the synchronized signals. In this way, each sensor sample falling within an annotated video interval was assigned the corresponding activity label. Finally, each recording was restricted to the temporal interval between the initial and final synchronization gestures, ensuring that video annotations and sensor data covered the same analysis period.
\section*{Data Records}\label{sec:data_records}

The dataset is deposited and available on Zenodo at  \href{https://doi.org/10.5281/zenodo.24496086}{https://doi.org/10.5281/zenodo.24496086}.
To ease the dataset exploration, visualization, and analysis, data were organized into CSV files. For each participant, a separate CSV file was generated containing the synchronized sensor signals and the corresponding activity labels. In addition, a single CSV file was created containing the demographic and anthropometric characteristics of all participants. The two datasets were linked through a common \textit{subject\textunderscore id} field, which uniquely identifies each participant and is consistently reported in both the individual sensor files and the demographic/anthropometric information file. This structure allows participant-specific sensor recordings to be readily associated with the corresponding demographic and anthropometric characteristics.

\textbf{Sensor data: } Sensor data are reported separately for each subject, in a consistent CSV file format. The filename is a six-character random alphanumerical code that links the sensor files to the specific subjects’ characteristics. 
The first column reports a unique timestamp, which is common to all sensor readings. The subsequent 20 variables represent inertial and PPG readings from the wearable devices, already aligned and synchronized. Data from the Nordic device is not included because the device did not record any PPG signals and was used solely for synchronization purposes. The last column represents the activity label obtained from the video annotation process.
Table~\ref{tab:sensor_data} describes the structure of each individual CSV file associated with sensor data. Each variable represents a column in the CSV file, and precise information is given on nomenclature and unit of measurements.
Acceleration data are expressed in units of gravitational acceleration (g), while angular velocity data are expressed in degrees per second (\textdegree/s). PPG signals are dimensionless and were retained in their original format. However, to improve consistency in signal representation across devices, the Polar PPG signal was scaled by a factor of ($2 \times 10^3$). This scaling resulted in comparable signal amplitude ranges across devices when considering band-pass-filtered signals (0.5–3.5 Hz).

\begin{table}[H]
    \centering
    \footnotesize
    \begin{tabular}{p{1cm} p{3cm} p{12cm}}
    \toprule
    \textbf{Column} & \textbf{Variable} & \textbf{Description} \\
    \midrule
    1 & \texttt{time} & Float number corresponding to the estimated timestamp in seconds. The sampling rate is equal to 128 Hz.\\
    \midrule
    2--21 & \texttt{sensor readings} & Float numbers representing sensor signals, stored in the following format: \texttt{device}\_\texttt{sensor}\_\texttt{channel}. The \texttt{device} includes \texttt{persimmon}, \texttt{shimmer}, \texttt{polar}; the \texttt{sensor} includes \texttt{acc} (accelerometer), \texttt{gyr} (gyroscope), \texttt{ppg} (photoplethysmography); the \texttt{channel} can be \texttt{x}, \texttt{y}, \texttt{z} for the inertial signals, and \texttt{red}, \texttt{green}, \texttt{infrared} for the PPG signal. Acceleration is expressed in g-force and angular velocity in degree/s. PPG is adimensional and retained its original scale. To make the different PPG signals comparable, PPG from Polar was multiplied by a factor of $2\times10^3$\\
    \midrule
    22 & \texttt{activity} & string array representing the annotated activity/task. It includes: \texttt{pre-task},
    \texttt{still},
    \texttt{using the phone},
    \texttt{drinking water},
    \texttt{using the computer},
    \texttt{stand up},
    \texttt{still (standing)},
    \texttt{sit down},
    \texttt{walking},
    \texttt{end of task}. The labels \texttt{still} and \texttt{still (standing)} denote seated and standing rest, respectively.\\
    \bottomrule
    \end{tabular}
        \caption{Variables for sensor-related data.    \label{tab:sensor_data}
}
\end{table}

Data availability for each wearable device is reported in Table \ref{tab:sensor_specs}. All devices recorded triaxial accelerometer data, which allowed precise syncronisation of all video-recordings and sensor readings. Persimmon and Shimmer devices also recorded triaxial angular velocity data, while Polar did not. Shimmer and Polar provided a single-channel PPG output (green led), while three channels (i.e., red, green, infrared lights) were available from the Persimmon device.

\begin{table}[h]
    \centering
    \footnotesize
    \begin{tabular}{lcccc}
    \toprule
    \textbf{Device} & \textbf{Accelerometer} & \textbf{Gyroscope} & \textbf{Photoplethysmography} & \textbf{Total columns} \\
    \midrule
    Persimmon & (x, y, z) &  (x, y, z) & red, green, infrared & 9\\
    Shimmer   & (x, y, z) & (x, y, z) & green & 7\\
    Polar     & (x, y, z) & $\times$   & green & 4\\
    \bottomrule
    \end{tabular}
    \caption{Sensor modalities available from each device. The axes or channels are indicated in parentheses when applicable.}
    \label{tab:sensor_specs}
\end{table}

\textbf{Demographic and anthropometric data: } 
Demographic and anthropometric information from all subjects is stored in a unique CSV file. The first column reports the \texttt{subject\textunderscore id}, which is a six-character random alphanumerical code that links the subjects' characteristics to the sensor files. The remaining nine variables report the age, sex, height, weight, BMI, skin phototype, arm length, forearm circumference, and fitness level. Table~\ref{tab:demographic_data} describes in detail the demographic and anthropometric information, along with their unit of measurement and range of values.

\begin{table}[H]
    \centering
    \footnotesize
    \begin{tabular}{c l p{13cm}}
    \toprule
    \textbf{Column} & \textbf{Variable} & \textbf{Description} \\
\midrule
1 & \texttt{subject\textunderscore id} & Six-character random alphanumerical code identifying the participant. It corresponds to the filename in the sensor data file.\\
\midrule
2 & \texttt{age} & Participant's age in years. Range: 23--71\\
\midrule
3 & \texttt{sex} & Categorical variable indicating the participant's sex (M/F). The sample includes 21 M and 27 F.\\
\midrule
4 & \texttt{height} & Participant's height, expressed in cm. Range: 155-185 cm.\\
\midrule
5 & \texttt{weight} & Participant's body weight, expressed in kg. Range: 43--90 Kg\\
\midrule
6 & \texttt{bmi} & Participant's body mass index (BMI), expressed in kg/m$^2$. Range: 16.9--33.6\\
\midrule
7 & \texttt{skin\textunderscore phototype} & Categorical variable indicating the participant's Fitzpatrick skin phototype (Types I--VI).\\
\midrule
8 & \texttt{arm\textunderscore length} & Participant's arm length, expressed in cm. Range: 46--61 cm.\\
\midrule
9 & \texttt{forearm\textunderscore circumference} & Participant's forearm circumference, expressed in cm. Range: 20--31 cm.\\
\midrule
10 & \texttt{fitness\textunderscore level} & Categorical variable indicating the participant's physical activity level (Sedentary, Light active, Moderately active, or Very active).\\
\bottomrule
    \end{tabular}
        \caption{Variables for demographic and anthropometric data.\label{tab:demographic_data}}
\end{table}

\section*{Data Overview}\label{sec:data_overview}

\begin{figure}[h]
    \centering
    \includegraphics[width=0.99\linewidth]{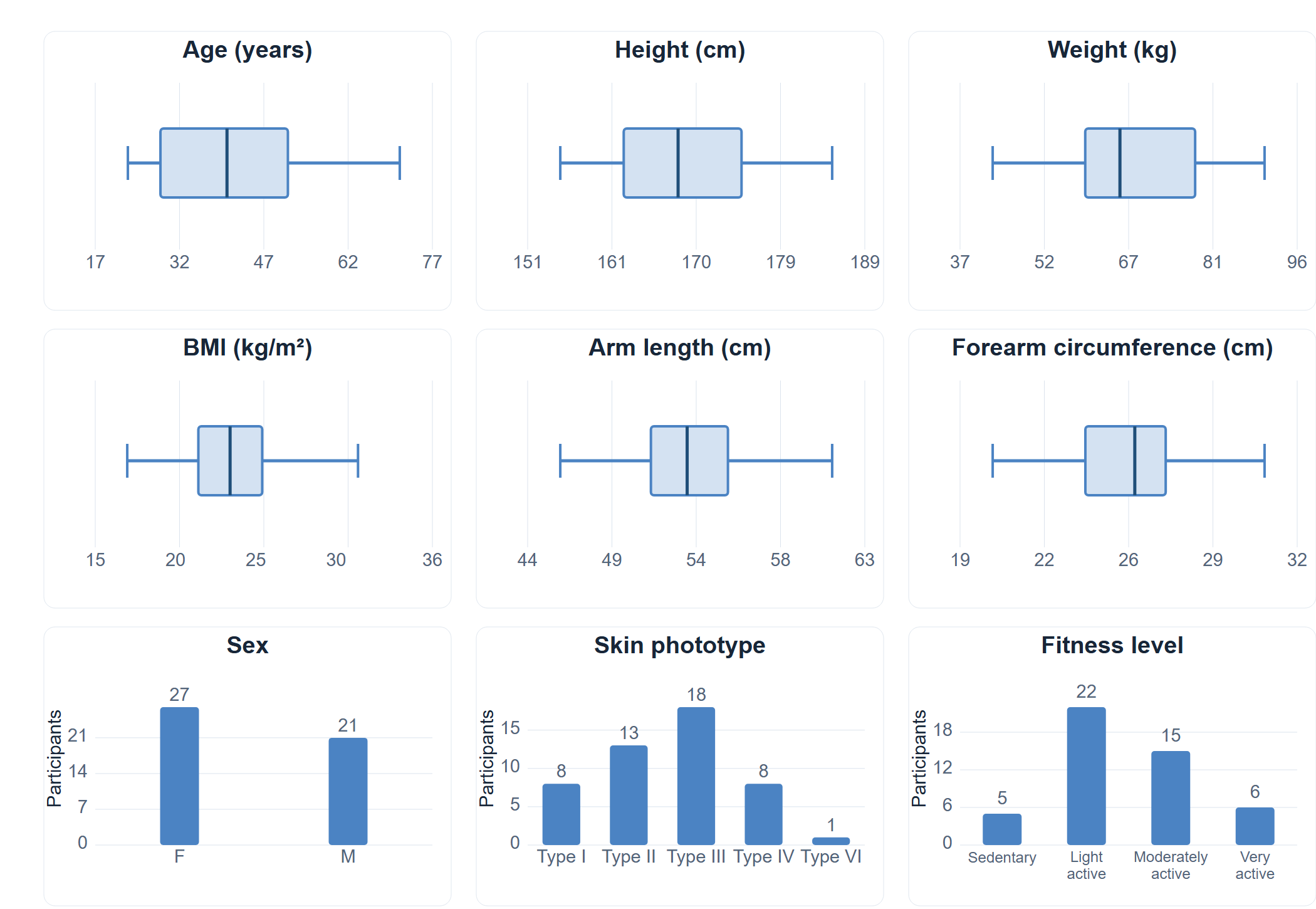}
        \caption{Distribution of demographic and anthropometric characteristics across the enrolled subjects.}
        \label{fig:anthropometrics}
\end{figure}

Figure \ref{fig:anthropometrics} shows the distribution of demographic and anthropometric characteristics of the enrolled subjects, along with the representativeness of each skin phototype.
Subjects had a median age of 40.5 years (IQR: 28.75--51.25; range: 23--71 years). 
Participants had a median height of 168 cm (IQR: 162--175 cm; range: 155--185 cm) and a median weight of 65 kg (IQR: 59--78 kg; range: 43--90 kg). The median BMI was 23.4 kg/m² (IQR: 21.46--25.38 kg/m²; range: 16.98--33.62 kg/m²). Overall, the median BMI and its interquartile range fall within the standard adult healthy-weight category (18.5--24.9 kg/m²), indicating that at least the central portion of the sample had BMI values in the healthy-weight range. However, the full range shows considerable variability, including values below 18.5 kg/m² and above 30 kg/m², corresponding to underweight and obesity categories, respectively. 
Median arm length was 53 cm (IQR: 51--55.5; range: 46--61 cm). Forearm circumference had a median of 25.7 cm (IQR: 23.75--27.0; range: 20--31 cm). Regarding skin phototype, Fitzpatrick type III was the most prevalent, accounting for 18 participants (37.5\%), followed by type II (13; 27.1\%), types I and IV (8 each; 16.7\% each), and type VI (1; 2.1\%). No participants were classified as type V. It is worth noticing that skin phototypes are unevenly represented, with types II and III together accounting for 64.6\% of participants, Type V missing from the dataset, and Type VI represented by a single subject.
Light active was the most prevalent category for fitness level, accounting for 22 participants (45.8\%), followed by Moderately active (15; 31.3\%), Very active (6; 12.5\%), and Sedentary (5; 10.4\%). Fitness levels were unevenly represented: Light active and Moderately active together accounted for 77.1\% of participants, while the Sedentary and Very active categories were less common.

\begin{figure}[H]
    \centering
    \includegraphics[width=0.8\linewidth]{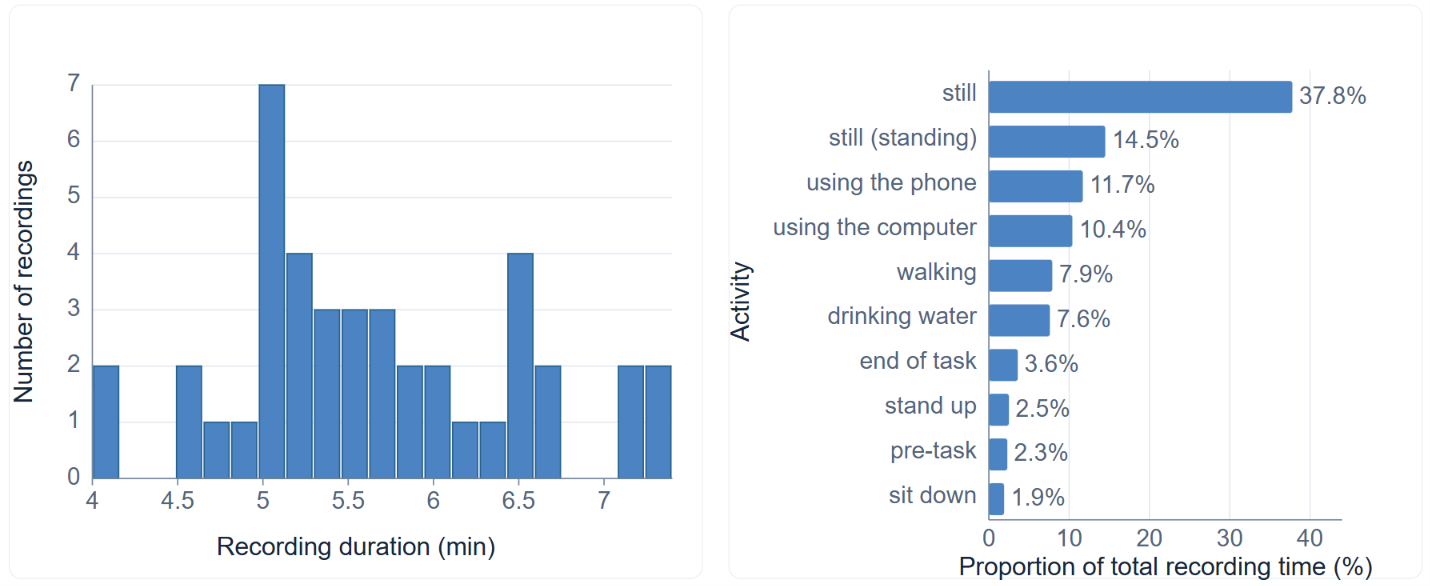}
        \caption{Distribution of recording durations across all subjects (left); Relative duration of each activity across all subjects (right).}
        \label{fig:recording_duration}
\end{figure}

Figure \ref{fig:recording_duration} reports the distribution of recording duration across subjects (left panel) and the proportion of each activity in the dataset (right). The median recording time per subject was 5.6 min (IQR: 5.2--6.3 min), with observed values ranging from 4.2 min to 7.2 min.
The activity duration analysis shows that \textit{still} (seated rest) was the most prevalent activity, followed by \textit{still (standing)}, \textit{using the phone}, and \textit{using the computer}. Walking and drinking water accounted for 7--8\% of the total duration, while \textit{stand up} and \textit{sit down} accounted for less than 5\% of total time. The remaining time was distributed across \textit{pre-task (2.3\%)} and \textit{end of task} (3.59\%).
These results exclude subjects 34--39, as activity annotations were missing from their recordings. Consequently, the reported percentages reflect only the recordings for which activity annotations were available.

\section*{Technical Validation}\label{sec:technical_validation}

\noindent \textbf{Missing data: } Acquisition-related issues were identified that affected the quality and completeness of the collected dataset. The recordings were inspected for missing sensor data and inconsistencies in the information required to synchronize physiological signals with activity annotations. This assessment identified a limited number of recording-specific issues, summarized in Table~\ref{tab:missing_data}.
In recording \texttt{b8v5y2}, the Shimmer PPG signal was considered unreliable due to incorrect positioning of the ear-clip probe during acquisition. In \texttt{y5m9b4}, incorrect positioning of the Polar sensor resulted in an abnormal noise pattern in the recorded PPG signal, while in \texttt{w4z1l6} the Persimmon strap was visibly loose throughout the session. In recording \texttt{d5m2r7}, the Polar PPG signal was acquired during the session but was not successfully stored by the mobile logging application, resulting in missing data for this sensor. In \texttt{v9p1h5}, saturation of the Shimmer accelerometer prevented the reliable synchronization of this device with the other sensors; therefore, Shimmer data are not provided for this recording. These issues affect the availability or reliability of the corresponding PPG signals and should therefore be considered when defining the data available for subsequent analyses.
A separate issue affected recordings \texttt{y8k4p1,r6v9a3,x1j5g8,g7n2t4,w3b6z9,j4f8c2}, for which Nordic accelerometer data were unavailable. Since these data were required to establish reliable temporal alignment between the reference video and the physiological signals, activity labels could not be assigned reliably to these recordings. Consequently, these recordings may still contribute to analyses that do not require activity-specific annotations, provided that the relevant physiological signals are available and passed the corresponding quality checks. Overall, Persimmon data are available in all recordings; Shimmer and Polar data in 47/48 recordings; Activity labels in 42/48 recordings. In the released files, the columns of unavailable sensors and the activity labels of unannotated recordings are filled with zeros.

\begin{table}[H]
    \centering
    \footnotesize
    \begin{tabular}{p{4cm} c p{10.5cm}}
    \toprule
    \textbf{Recording} & \textbf{Affected data} & \textbf{Technical issue} \\
    \midrule
    \texttt{b8v5y2} & Shimmer &
    Incorrect positioning of the Shimmer ear-clip probe during acquisition. PPG quality is compromised. \\ \midrule
    \texttt{y5m9b4} & Polar &
    Incorrect sensor positioning associated with an abnormal noise pattern in the recorded PPG signal. \\ \midrule
    \texttt{w4z1l6} & Persimmon &
    Strap visibly loose throughout the session. PPG quality is affected. \\ \midrule
    \texttt{d5m2r7} & Polar &
    Polar data acquired during the session but not successfully saved by the mobile logging application. \\ \midrule
    \texttt{y8k4p1, r6v9a3, x1j5g8, g7n2t4, w3b6z9, j4f8c2} & Activity labels &
    Nordic accelerometer data unavailable, preventing reliable alignment of
    the reference video with the physiological signals. \\ \midrule
    \texttt{v9p1h5} & Shimmer &
    Saturation of the accelerometer data from Shimmer, preventing correct synchronization and alignment with the other sensors. All Shimmer data are not made available for this recording. \\ 
    \bottomrule
    \end{tabular}
    \caption{Recording-specific acquisition issues affecting sensor data or activity annotation.}
    \label{tab:missing_data}
\end{table}

\noindent \textbf{Temporal drift: } As described previously, data from all wearable devices were temporally aligned using the initial arm movements. To assess the stability of temporal alignment throughout each recording, temporal drift was evaluated by comparing the relative timing of the final arm movements across devices. The median observed drift was 72 ms (IQR: 47–94 ms), with 80\% of the values below 100 ms. Larger values were observed only in two cases: Polar in recording \texttt{r6v9a3} (305 ms) and Shimmer in \texttt{o7l2b5} (367 ms). Previous studies on PPG-based heart rate estimation have investigated analysis windows ranging from approximately 5 to 10 s \cite{reiss2019deep, wojcikowski2020, lampier2022}. Relative to these window durations, the median observed drift represents approximately 0.7–1.4\% of the analysis window length. This indicates that the residual temporal misalignment is small compared with the temporal scale commonly adopted for window-based heart rate estimation.\\

\noindent \textbf{Comparison of wearable devices for PPG-based heart rate estimation:}
A preliminary evaluation of heart rate (HR) estimation across devices was conducted on the entire dataset. A unified processing pipeline was applied to the green-LED PPG signals of the three devices. The data processing methodology and preliminary results are presented in the following.

\begin{figure}[h]
    \centering
    \includegraphics[width=0.8\linewidth]{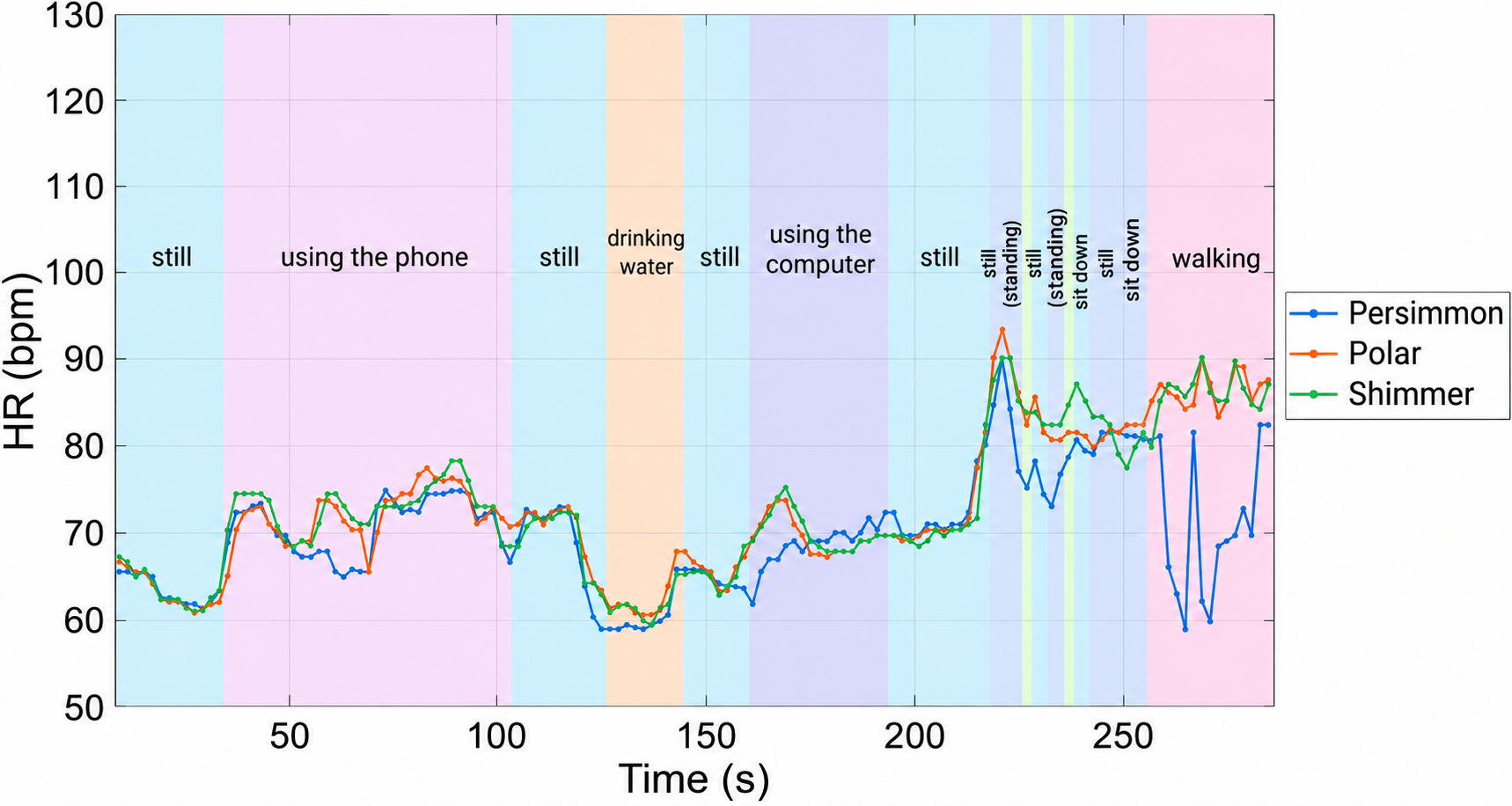}
        \caption{Heart-rate estimates across devices and the corresponding activity intervals.}
        \label{fig:hr_estimates}
\end{figure}

\noindent \textit{Segmentation}: HR was estimated using 12s-long windows with 2s-slide. The overlap (10s) correspond to 83\% of window size.\\
\textit{Filtering}: signals were filtered using a finite impulse response (FIR) band-pass filter with cut-off frequencies of 0.5 Hz and 3.5 Hz (linear phase, 513 coefficients, Hamming window), applied causally with compensation for 2-s group delay. The DC offset was estimated from the first 5 s of each recording, and the filtered output of that segment was discarded to allow for filter settling. \\
\textit{Beat detection}: Systolic peaks were detected from the filtered PPG signals using the method presented by Elgendi et al. \cite{elgendi2013}, with positive samples squared and two moving averages computed using windows of 0.11 s and 0.67 s. Candidate regions were identified when the short moving average exceeded the long moving average plus an adaptive offset, set to 2\% of the mean squared-signal amplitude over the preceding 2 s. Regions shorter than 0.11 s were discarded, and the systolic peak was selected as the maximum filtered PPG sample within each remaining region.\\
\textit{HR estimation}: Inter-beat intervals (IBIs) were calculated
between consecutive systolic peaks and converted to instantaneous HR values
as $60/\mathrm{IBI}$. Estimates outside the physiological range of
30--210~bpm were discarded, and the window-level HR was calculated as the
median of the remaining values, provided that at least three valid IBIs were
available. Figure~\ref{fig:hr_estimates} shows the resulting HR estimates for one
recording, together with the corresponding activity labels. 

\begin{figure}[h]
    \centering
    \includegraphics[width=0.9\linewidth]{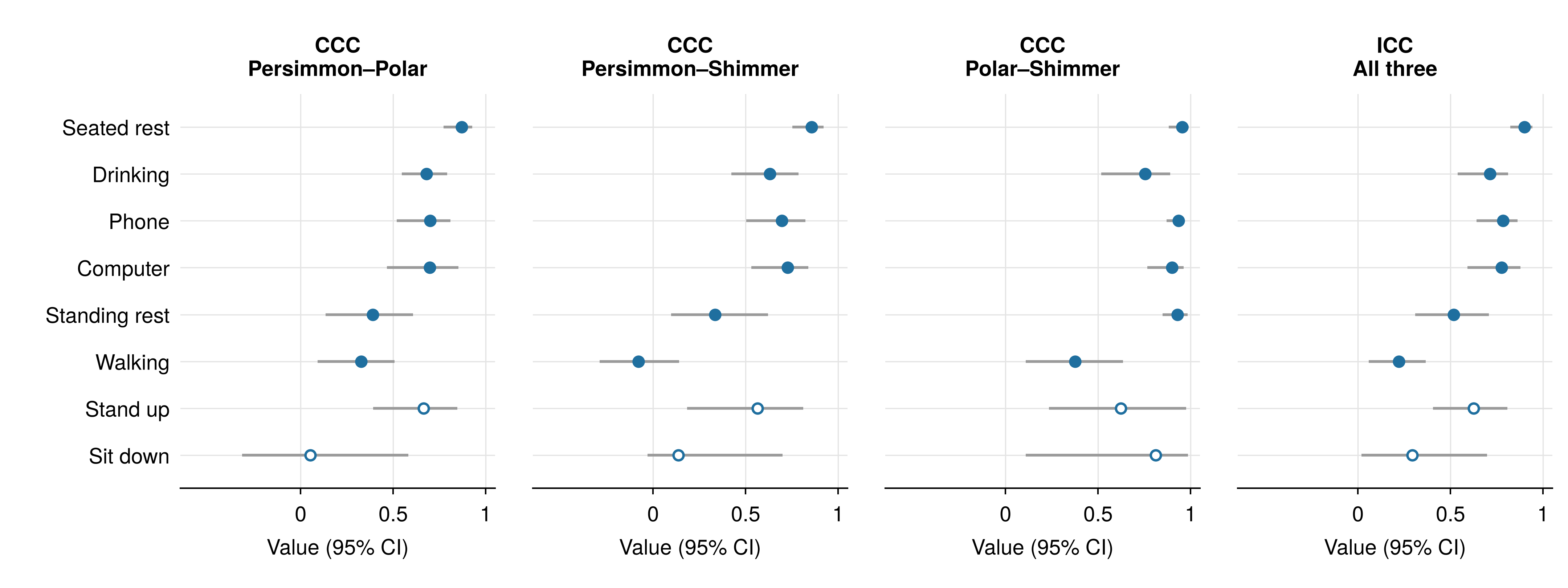}
    \caption{Activity-specific pairwise concordance correlation coefficient (CCC) and three-device intraclass correlation coefficient (ICC). Points indicate the estimated coefficient and bars indicate the corresponding 95\% participant-level confidence intervals. Open markers: postural transitions.} 
    \label{fig:forest_activity}
\end{figure}

\noindent \textit{Statistical analysis}: Pairwise agreement between devices was assessed using Lin's concordance correlation coefficient (CCC) \cite{lin1989}, which accounts for both correlation and deviations from perfect agreement. Concordance was classified descriptively as poor ($<0.5$), moderate ($0.50$--$0.75$), good ($0.75$--$0.90$), or excellent ($>0.90$), with interpretation considering confidence intervals (CIs) \cite{koo2016}.
Overall agreement among the three devices was evaluated using a two-way, single-measure, absolute-agreement intraclass correlation coefficient (ICC(A,1)) \cite{mcgraw1996}. This approach accounts for systematic differences between devices. Since the devices represented specific measurement systems rather than a random sample of devices, the ICC was interpreted as agreement among the three evaluated devices. ICC results were interpreted using the same descriptive categories and their corresponding CIs. Since overlapping windows from the same participant are not independent, 95\% CIs were obtained using a participant-level cluster bootstrap (1000 bootstrap iterations with resampling). \\
\textit{Results}: Overall, Polar and Shimmer showed good concordance (CCC = 0.86), whereas both comparisons involving Persimmon showed moderate concordance (CCC = 0.65--0.68), with a three-device ICC of 0.73 and a mean absolute error of 6.0--6.1 bpm between Persimmon and the comparison devices. Figure \ref{fig:forest_activity} reports the resulting agreement and concordance, which varied substantially across activities. 

Seated rest showed the highest agreement (CCC = 0.86--0.95, ICC: 0.90), followed by seated tasks (CCC = 0.63--0.73), whereas walking, sitting down, and standing rest exhibited the lowest concordance and largest errors. The three-device ICC followed the same overall pattern. Polar and Shimmer consistently agreed more closely with each other than either did with Persimmon, although agreement between all devices decreased during walking. The lower agreement during movement is consistent with increased susceptibility to motion artifacts, while the differences between standing up and sitting down may reflect changes in sensor–skin coupling and arm position \cite{ray2023,charlton2025}. However, transition results should be interpreted cautiously because they were based on fewer observations and had wider confidence intervals. Overall, the results indicate that agreement depended on both activity and posture, with overlapping CIs limiting conclusions about differences among intermediate conditions.

\section*{Usage Notes}

The dataset is provided in a structured format to facilitate reuse. All files are distributed in standard formats (CSV for \textit{Sensor Data}, and a CSV for \textit{Clinical Data}, which reports demographic and anthropometric data). Data files are accessible using common programming languages such as \texttt{Python} or interfaces. Participants are identified by a six-character alphanumeric code, which also identifies the filename of the corresponding sensor recording. 

Before selecting and processing recordings, users should consider the following points:
(i) Unavailable channels are zero-filled and should not be interpreted as valid measurements.
(ii) Six recordings have no reliable activity annotations (Table \ref{tab:missing_data}); these recordings can still be used for analyses that do not require activity labels.
(iii) Three recording-device combinations were affected by acquisition issues (Shimmer probe positioning, Polar sensor positioning and noise, and a loose Persimmon strap). These were excluded from the descriptive analyses reported in this manuscript.
(iv) All signals are aligned on a common time grid (128 Hz), and the \texttt{time} variable represents time relative to the synchronisation reference and not an absolute timestamp.

To support reproducibility, Python scripts to reproduce the signal-processing and agreement analyses reported in this paper are provided in Section \hyperref[sec:code_availability]{Code Availability}. The scripts can either be run from the command line or from an IDE. The scripts enable users to:
(a) Compute window-level HR for each device using the green-LED PPG signal. The implemented processing refers to the pipeline described in Section \hyperref[sec:methods]{Methods}. Namely, band-pass filtering (0.5--3.5 Hz), peak detection, and window activity-labelling by a proportion criteria;
(b) Evaluate agreement between device pairs, by means of descriptive statistics (Mean Absolute Error, Root Mean Square Error, Bias, Bland--Altman Limits of Agreement, Pearson Correlation Coefficient, Lin's Concordance Correlation Coefficient, Percentage of windows within 5 and 10~bpm, and Mean Absolute Percentage Error), and across all three devices (Intraclass Correlation Coefficient). Agreement is evaluated both overall and by activity, with 95\% CIs estimated with participant-level cluster bootstrap;
(c) Plot window-level HR for a selected recording, with annotated activity intervals;
(d) (\textit{Optional}) Cross-check the implemented Pearson Correlation, Concordance Correlation and Intraclass Correlation Coefficients against independent reference implementations of standard \texttt{Python} modules.

Device exclusions can be specified in a user-editable file, allowing users to apply different inclusion criteria; flat PPG signals are also automatically detected and excluded. The raw signals are provided at full resolution, allowing users to implement alternative processing pipelines or investigate other aspects of the dataset.
Researchers are are encouraged to adapt and extend them for advanced analyses.

\section*{Data Availability}\label{sec:data_availability}
The dataset generated and analyzed during the current study has been deposited in the Zenodo repository and is 
publicly available at 
\href{https://doi.org/10.5281/zenodo.24496086}{https://doi.org/10.5281/zenodo.24496086}.  
The dataset adheres to the FAIR principles. It 
includes DOI and detailed metadata (Findable); it is openly available under the Creative Commons Attribution 
4.0 International license (Accessible); it includes standardized file formats (\texttt{csv}) and clear documentation 
(Interoperable); it comprises comprehensive description of sensors, protocols, and annotations (Reusable). All 
data collection procedures complied with the General Data Protection Regulation (GDPR) and received approval 
from the appropriate institutional ethics committee. Prior to publication, all personal identifiers were removed 
or pseudonymized, and only non-identifiable sensor recordings and demographic information necessary for 
research purposes were included.

\section*{Code Availability}\label{sec:code_availability}
To support reuse and reproducibility, example scripts are provided together with the dataset repository at \href{https://github.com/smilies-polito/W3-PPG}{https://github.com/smilies-polito/W3-PPG}. These scripts allow users to load raw sensor data, visualize annotations, and compute basic descriptive statistics (see Usage Notes for examples).   

\bibliography{biblio}
\section*{Acknowledgements} 
This research was funded by the European Union’s Horizon 2020 research and innovation programme under grant agreement No. 101129713 (PERSIMMON — Personalized Sustainable Smart Patch Omnificence)

\section*{Author contributions}
S.E., D.B. and L.B. designed the body sensor network used for data collection; 
G.A. and L.B. designed the study protocol and obtained ethical approval;
S.E., D.B., I.R., G.O., G.A., and L.B. recruited the participants;
S.E. and D.B. collected the data;
S.E. and D.B. contributed to the annotation process;
S.E., D.B., I.R., G.A., and L.B. curated the dataset, performed computational work and prepared the database for open release;
S.E., D.B., I.R., and L.B. performed the technical validation of the dataset and contributed to the data visualization;
S.E., D.B., I.R., and L.B. drafted the manuscript;
L.B., I.R., G.A. and G.O. revised the manuscript;
G.O. provided financial support.
All authors reviewed and approved the final version of the manuscript. 

\section*{Competing Interests}
The authors declare no competing interests.

\end{document}